\documentclass[11pt,letterpaper]{article}
\usepackage[T1]{fontenc}
\usepackage{lmodern}
\usepackage[letterpaper,left=1.02in,right=1.02in,top=.86in,bottom=.83in]{geometry}
\usepackage{graphicx,booktabs,amsmath,array,tabularx,xcolor,caption}
\usepackage[hidelinks]{hyperref}
\hypersetup{pdftitle={SpireNet: Search-Free Reinforcement Learning across Six Characters in Slay the Spire 2},pdfauthor={Haobo Huang}}
\newcommand{\term}[1]{\textbf{#1.}\ }
\begin{document}
\begin{center}
{\LARGE\bfseries SpireNet: Search-Free Reinforcement Learning\\[2pt] across Six Characters in \textit{Slay the Spire 2}\par}
\vspace{5pt}{\large Haobo Huang}\par
December 8, 2026
\end{center}
\begin{abstract}\noindent
A deck-building agent selects cards long before it knows which enemies and rewards it will encounter. We describe SpireNet, a family of six character-specific policies trained by asynchronous reinforcement learning and deployed greedily in the original game engine. On build 0.114.0, six public checkpoints won 5,510 of 6,000 ordinary solo Ascension-10 games on standard development panels. Each character played 1,000 runs. Because several characters share seeds, the panels contain 2,400 distinct seed strings. A bootstrap preserving that overlap gives a 95\% interval of 91.07--92.58\% around the 91.83\% equal-character win rate. The endpoints also reveal a gap between practicing and acquiring a strategy. A Silent specialist gained 6.8 percentage points (pp) when given a Shiv deck in combat and 0.9 pp over its parent from natural starts. With the released Silent weights frozen, moderate external steering raised the share of end decks meeting a Shiv criterion from 0.65\% to 33.25\%. The paired win-rate change was $+0.60$ pp, with a 95\% interval spanning zero. For Defect, small-model continuation won more games at a fixed compute deadline. In a separate equal-update comparison, direct expansion outperformed a distilled initialization. We document the policies' ancestry, trace one recorded decision from an offered card to its later use, and provide programmatic checks of the checkpoints, outcomes, and paired comparisons.
\end{abstract}
\section{Introduction}
In \textit{Slay the Spire 2}, taking a card changes which hands can be drawn over the rest of the run. A card with a strong immediate effect can crowd out a more important draw many floors later. Conversely, a card that is valuable in a completed build can be a poor early pick. A single player must solve both problems with the resources obtained along one randomly generated route. At Ascension-10 (A10), a complete run spans three acts and concludes with two consecutive bosses in the final act (four bosses in total). Our endpoint is therefore a win starting with the ordinary deck and ending after the second boss of the final act.

\begin{figure}[!htbp]
\centering
\includegraphics[width=.95\linewidth]{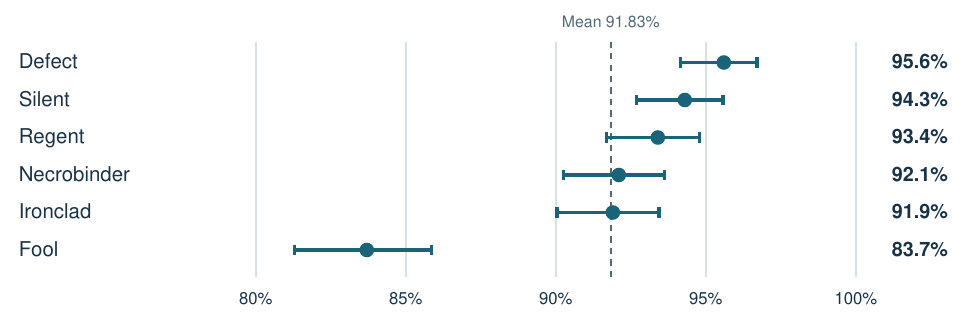}
\caption{Greedy release performance on six standard development panels, with pointwise 95\% Wilson intervals for each fixed policy (1,000 starts per character). The vertical dashed line marks the equal-character mean (91.83\%; 95\% seed-cluster interval 91.07--92.58\%, Section~\ref{sec:release} and Appendix~\ref{app:panels}).}
\label{fig:release}
\end{figure}

SpireNet exposes the host's public state and legal candidates to an entity transformer. The same trained policy for a character chooses combat actions and strategic actions such as drafting, shopping, and route selection. The six characters have different card pools and mechanics. Training histories include shared ancestors, per-role optimization, and, on some branches, teacher demonstrations. Figure~\ref{fig:release} shows an 11.9-percentage-point (pp) spread between the extremes under one release protocol. We study how these policies were built (Sections~\ref{sec:decision}--\ref{sec:lineage}), how the released models perform and where they still lose (Section~\ref{sec:release}), what training and steering interventions transfer to complete games (Sections~\ref{sec:growth}--\ref{sec:transfer}), and how full-game outcomes respond to observation, imitation, and host changes (Section~\ref{sec:runtime}).

Three comparisons answer different questions. First, we replay two complete deployments on the same starts, retaining cases where the newer release lost a game the earlier one won. Second, we compare specific training pipelines at equal allocated compute or at equal optimizer updates. Third, we hold a mature checkpoint fixed and vary one observation resource on fresh seeds. These experiments use different policies and observation units. We report the version, sample, and comparator alongside each result.

\section{From a game screen to an action}\label{sec:decision}
A policy must compare actions with different meanings and different numbers of targets. Picking a card refers to an offer. Playing an attack can refer to a card and an enemy. The original-game host provides a frame at a decision point, including the current prompt, entity tables, and rows for available actions. The encoder assigns one token each to the global state, decision prompt, and entities such as the acting character, individual cards, monsters, relics, and menu options. Numeric values accompany discrete identities. For example, an enemy's displayed intent is attached to that enemy. The host supplies rule-derived features alongside the public observations. An action carries links to the entities on which it operates.

The transformer contextualizes the entity tokens once for the frame. The policy then scores each candidate using its action embedding and the contextual representations of its source, target when applicable, acting seat, and global state. This permits a common scoring head to select from a variable number of cards, enemies, or menu options. Padding and configured interface masks are applied before taking the highest eligible score. The chosen row goes back to the host, which applies it and advances the game to its next decision. Appendix~\ref{app:decision} details the row schema, interface masks, and logged decision horizons across the six characters.

\begin{figure}[!htbp]
\centering
\includegraphics[width=.98\linewidth]{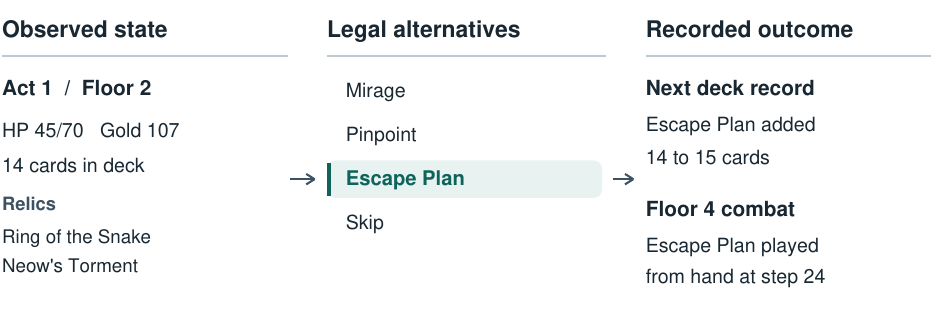}
\caption{A released Silent policy acquires and uses a card in the first listed development game. The middle column gives every alternative on the reward screen. Inventory and combat entries confirm the subsequent events.}\label{fig:decision-example}
\end{figure}

Figure~\ref{fig:decision-example} follows the first card-reward prompt of seed \texttt{P85S8TYPUQM6}. Escape Plan occupied the third offer slot. The action log records its selection, the deck immediately acquiring a copy, and a later play from hand. The same run finished with four bosses defeated. That terminal result belongs to the actual sequence of 1,208 decisions. Estimating what Mirage, Pinpoint, or skipping would have done requires replaying those alternatives from the same state. The companion archive supplies the records used for the figure and the locations of their source lines.

\section{Training lineage and learning system}\label{sec:lineage}
\subsection{Ancestry, scale transitions, and pretraining}
Development began with a shared policy because all characters interact with the same map, reward, shop, and combat interfaces. Card pools and character resources then make the value of a legal choice depend on who is playing. The early system trained a small policy by PPO on a mixture of characters at the lowest ascension. It subsequently varied the ascension distribution as the policy improved. The production specialists trained at A10. Difficulty selection and later interventions were operator decisions. The historical software release documents the curriculum and the teacher-to-student training procedure \cite{code}. Appendix~\ref{app:lineage} records the full checkpoint release history and earlier monitoring snapshots.

\begin{figure}[!htbp]
\centering
\includegraphics[width=.98\linewidth]{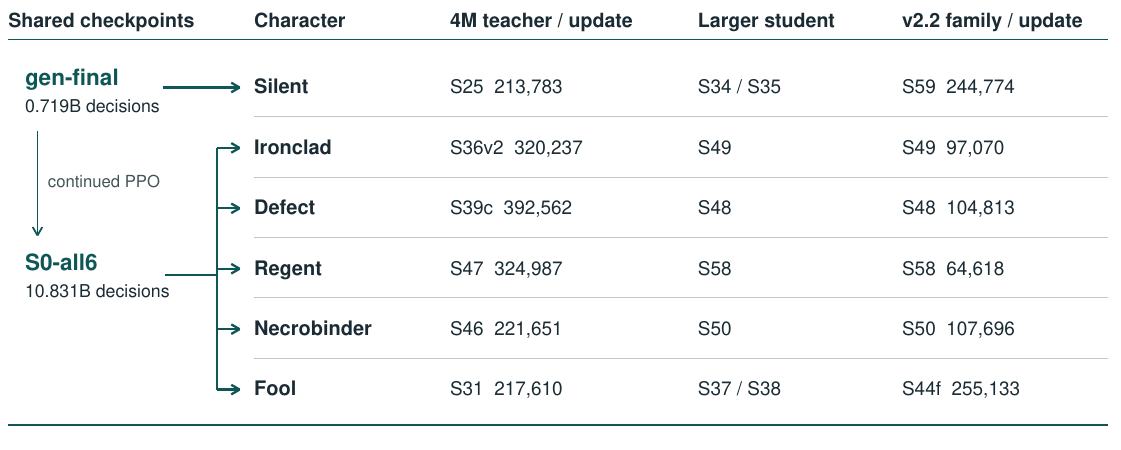}
\caption{Training routes for the six released families. The figure follows archived initialization and teacher records from the shared checkpoints to the small specialists and larger students. The last column gives the family and local update of each exported v2.2 policy. Intermediate continuations and individual feature migrations are omitted. A student trained to imitate a teacher starts a new parameter trajectory.}\label{fig:lineage}
\end{figure}

\paragraph{Two shared starting points.} The first archived generalist in Figure~\ref{fig:lineage} had seen 719 million decisions. The ordinary Silent branch split here and developed its own small policy. Shared training continued on another branch to 10.831 billion decisions. Five ordinary specialists trace their small-network stage to that later checkpoint. An intermediate shared training log contains completed Fool A10 games, establishing that the character was already present by that stage. The two branch points differ by more than ten billion inherited decisions as well as by the character exposure captured during those decisions.

\paragraph{Moving between scales.} The Silent and Fool branches first moved from approximately 4M to 19M parameters on game build 0.113.1. On Silent, the small teacher won 810 of 1,000 previously sealed starts. The larger student first learned the teacher's policy and value and later resumed PPO. The open release from the next game build still contained a 4M Ironclad, whereas Defect had already moved to a larger network. All six roles had public 19M-class policies by v2.1. Five v2.2 policies use eight transformer layers with character-specific control modules. The released Defect has twelve. Update numbers in the figure identify checkpoints within families. For example, a Defect teacher at update 392,562 preceded the larger released student at update 104,813 because the student began its own counter.

\paragraph{A three-hour initialization test.} To measure the short-run value of pretraining, two additional 4M Fool policies received three hours of A10 training apiece on build 0.114.0. The random initialization won 0 of 2,000 starts after training. The policy initialized from the later shared checkpoint went from 337 to 503 wins on the same two 1,000-start panels, gaining 312 games and losing 146 relative to its own starting point. At a checkpoint matched to the random arm's raw sample count, the inherited policy won 514. Pretraining supplied a measurable early advantage in this experiment. Estimating its effect on asymptotic performance would require longer trajectories and independent training seeds.

\subsection{What the saved learner configurations specify}
During training, actors play games and supply trajectories to a PPO learner \cite{ppo}. The policy assigns probabilities to the legal choices available at each decision. PPO uses the likelihood ratio of the sampled action under the updated and behavior policies, with the saved clipping threshold set to 0.2. Generalized advantage estimates use discount 1.0 and $\lambda=0.99$ for both combat-scale and strategic decisions \cite{gae}. Value and auxiliary predictions share the representation. The checkpoint configuration assigns coefficients 0.5 to the value loss, 0.25 to the win target, and 0.1 each to remaining floors and HP. The win target can be assigned after the run terminates, even when a particular decision occurred many floors earlier.

Across the six release checkpoints, the saved minibatch size is 8,192, with one PPO epoch, gradient clipping at 1.0, and EMA decay 0.9994. All backbones use width 384, eight attention heads, and feed-forward width 1,536. Defect has twelve layers; the other five have eight. The additional character-specific components and the differing backbone depths yield 20.35--27.86 million parameters. At deployment, the evaluator loads the EMA parameters and takes a greedy action. The settings shown here identify the final configurations. Early runs and distillation stages followed their own schedules.

\term{Where long games cost supervision} An unfinished run can outlive the actor's buffer limit. Releasing sealed segments before the outcome arrives prevents the collector from assigning final-win labels to those actions. Two four-GPU Silent schedules provide a direct measurement. Raising the decision cap from 1,024 to 1,536 reduced the masked fraction from 43.13\% to 0.80\% on one schedule and from 42.90\% to 0.96\% on the other. Retained labeled actions per allocated GPU-hour rose by 83.5\% and 72.8\%, respectively. These observations measure the supply of terminal supervision. Their experimental unit is a timed training window. Appendix~\ref{app:features} gives its counting rule and separates it from win-rate measurements on frozen policies.

\section{Evaluation of the public release}\label{sec:release}
\subsection{Six-character release outcomes}
The December 3 local evaluation loaded the six weight files subsequently distributed in the v2.2 release and ran the original Windows game assembly at v0.114.0 \cite{release}. Each role played 1,000 ordinary solo A10 starts from its designated development bank, with unrestricted (``free'') natural acquisition, baseline deployment rules, and greedy inference. A victory required the final victory terminal with four bosses beaten. Each dispatched seed contributes one final result. All 6,000 release evaluations ended in wins or losses. The older comparison includes one aborted Defect run, counted as a nonwin. The seed lists and weight digests identify the exact comparison in Appendix~\ref{app:access}. Table~\ref{tab:release} compares both deployments on matched seeds.

\begin{table}[htbp]
\centering
\caption{Previous and v2.2 local deployments on identical seeds per character. Rescues are previous nonwins that became wins. Regressions are previous wins that became nonwins.}\label{tab:release}
\small
\begin{tabular}{@{}lrrrrr@{}}\toprule
Character & Release update & Previous wins & v2.2 wins & Rescues & Regressions\\\midrule
Ironclad & 97,070 & 925 & 919 & 54 & 60\\
Silent & 244,774 & 930 & 943 & 47 & 34\\
Defect & 104,813 & 947 & 956 & 40 & 31\\
Regent & 64,618 & 936 & 934 & 43 & 45\\
Necrobinder & 107,696 & 912 & 921 & 67 & 58\\
Fool & 255,133 & 821 & 837 & 99 & 83\\\midrule
All & & 5,471 & \textbf{5,510} & 350 & 311\\\bottomrule
\end{tabular}
\end{table}

The mean win rate is 91.83\% when all characters receive equal weight. The previous deployment won 91.18\%. The difference of 39 games ($+0.65$ pp) hides 661 changed outcomes, over one in ten character--seed pairs. Fool contributed the largest counts in both directions. Ironclad and Regent had more regressions than rescues. Differences between these deployments include the weights and matching observation configurations. Preserving shared seeds in the resampling gives a paired 95\% interval of $[-0.22,1.50]$ pp for the average change (Appendix~\ref{app:panels}). The panel is useful for longitudinal tracking. Independent evaluation after checkpoint selection would measure generalization to previously unexamined starts.

\subsection{Where the released policies lost}
We returned to the final episode records and joined the terminal room, act, and number of bosses already defeated to every scored start. A run that died in a boss room after beating three bosses counts against boss four. Each of the 490 losses maps to exactly one terminal room (Table~\ref{tab:deaths}). This produces a measure of how often a terminal encounter accounts for a lost run, while retaining the number of runs that reached the final fight.

\begin{table}[!htbp]
\centering
\caption{Terminal-room counts among 1,000 starts per character. B1 to B4 denote bosses in encounter order. B3 and B4 are both in the final act. The last column counts runs that beat at least three bosses.}\label{tab:deaths}
\small
\begin{tabular}{@{}lrrrrrrr@{}}\toprule
Character & Ordinary fight & Elite & B1 & B2 & B3 & B4 & Reached B4\\\midrule
Ironclad & 4 & 12 & 16 & 11 & 7 & 31 & 950\\
Silent & 6 & 9 & 7 & 4 & 8 & 23 & 966\\
Defect & 3 & 10 & 9 & 6 & 6 & 10 & 966\\
Regent & 4 & 12 & 10 & 8 & 6 & 26 & 960\\
Necrobinder & 3 & 21 & 11 & 9 & 6 & 29 & 950\\
Fool & 8 & 23 & 39 & 16 & 14 & 63 & 900\\\midrule
All & 28 & 87 & 92 & 54 & 47 & 182 & 5,692\\\bottomrule
\end{tabular}
\end{table}

Boss rooms accounted for 375/490 losses (76.5\%). The fourth boss alone accounted for 182/490 (37.1\%), or 182/5,692 (3.2\%) among runs that reached it. Fool lost 63/900 final encounters (7.0\%). Defect lost 10/966 (1.0\%). The endpoint records the encounter in which the run ended. It also reflects how earlier card, route, and potion choices shaped the state on entry. Isolating the value of a different combat choice would require replay from the same entry state with an alternative action.

\section{Capacity under two training budgets}\label{sec:growth}
Two Defect experiments asked different questions about expanding an established policy (Figure~\ref{fig:control-growth}; paired summaries in Appendix~\ref{app:controls}). The first fixed the compute allocation and allowed the two training pipelines to spend it differently. The second fixed the amount of online training after initialization. In both cases, each pair of frozen policies played the same full-game starts within its experiment.

\paragraph{A fixed allocation.}
On build 0.113.1, a 4M-class teacher won 789 of 1,000 games. One branch continued this policy. The other distilled a 19M-class student and continued training it. After 48 allocated GPU-hours, the smaller continuation won 815 games and the larger pipeline won 766 (Figure~\ref{fig:control-growth}A). Switching from the smaller policy to the larger one recovered 101 games and lost 150, a paired difference of $-4.90$ pp (95\% interval $[-7.99,-1.81]$). The larger branch had accumulated 34.27 active GPU-hours at this checkpoint. At 48.13 active GPU-hours it won 776 games, by which time it had occupied 61.86 allocated GPU-hours. This distinction changes what an equal-budget comparison measures.

\begin{figure}[!htbp]
\centering
\includegraphics[width=.97\linewidth]{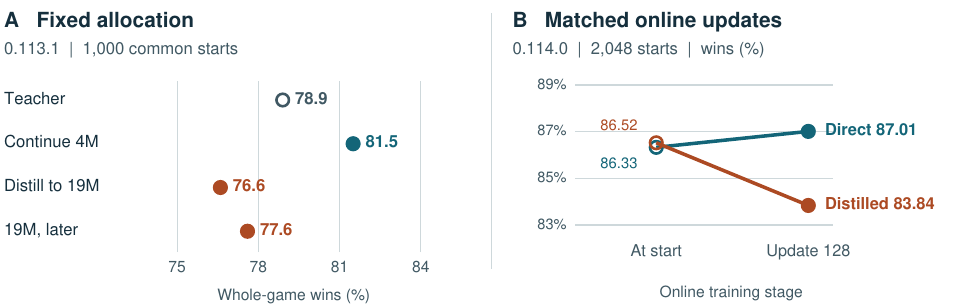}
\caption{Defect under two training budgets. The first three rows of panel A show the initial policy and the two 48-allocated-GPU-hour outcomes. The fourth row gives the later active-time endpoint. Panel B follows two larger initializations before and after the same number of online updates. Each panel uses its own seed bank and game build.}\label{fig:control-growth}
\end{figure}

\paragraph{A fixed number of online updates.}
On build 0.114.0, two larger networks inherited information from the same 4M Defect teacher, update 392,562. Direct growth mapped teacher parameters into an 18.75M layout. A second pipeline distilled the teacher for six hours into an 18.45M layout. Both then used a fresh AdamW optimizer, the same training seed, natural starts, and 128 updates of online learning. Their initial policies won 1,768 and 1,772 games on 2,048 evaluation starts. At update 128 they won 1,782 and 1,717 (Figure~\ref{fig:control-growth}B). Direct growth recovered 229 seeds and lost 164 relative to the distilled pipeline, a difference of $+3.17$ pp $[1.28,5.07]$. The two branches consumed 1.588 million and 1.589 million additional samples, respectively.

The allocation experiment favored continuing the smaller network at that deadline. Once expansion was the chosen operation in the second experiment, the directly initialized branch retained more full-game wins through its first 128 updates. Game-seed uncertainty covers the two recorded optimization paths. Replicating the training runs would measure how often this ordering persists across initializations and experience streams.

\section{Combat practice and voluntary deck building}\label{sec:transfer}
\subsection{Supplied-deck combat practice versus natural starts}
A Shiv deck rewards the Silent for generating and playing many low-cost attacks. Training on such decks can change combat execution without changing how often the agent acquires their enabling cards. We examined the two decisions separately on build 0.113.1 (Figure~\ref{fig:control-transfer}; paired cells in Appendix~\ref{app:controls}).

\paragraph{Holding the starting deck fixed.}
A 19M Silent parent at update 22,536 branched into a specialist that mixed natural starts, exploratory actors, and practice from constructed combat states. The specialist at update 29,665 and its parent each fought from 100 recorded combat entries with supplied decks, using ten redraws per entry. On the Shiv deck, the parent won 900 of 1,000 fights and the specialist won 968 ($+6.8$ pp). The change comprised 77 recovered fights and nine new losses. On the poison reference deck, the counts were 969 and 968 ($-0.1$ pp). Across these two decks, the specialist's observed improvement was concentrated on the practiced challenge.

\begin{figure}[!htbp]
\centering
\includegraphics[width=.97\linewidth]{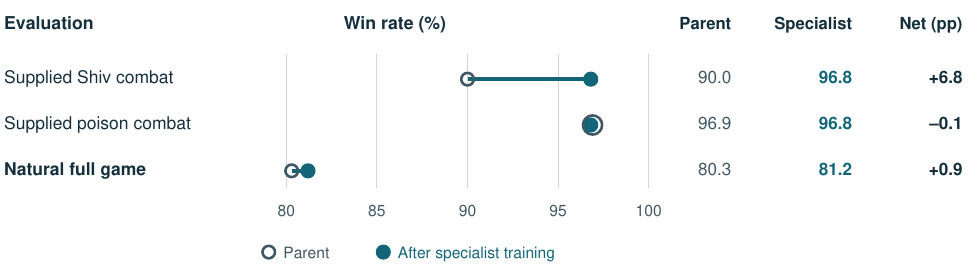}
\caption{The same Silent parent and specialist evaluated on supplied-deck combat and natural full games (highlighted in bold). Each row contains 1,000 comparisons. The two combat rows group redraws within 100 entries; on the poison row, the parent ring surrounds the overlapping specialist dot. The full-game row uses 1,000 natural starts.}\label{fig:control-transfer}
\end{figure}

\paragraph{Starting from the first floor.}
On 1,000 paired natural starts, the parent won 803 games and the specialist won 812 (Figure~\ref{fig:control-transfer}). Full-game changes went in both directions: 110 starts changed from a loss to a win and 101 from a win to a loss. The net gain was $+0.90$ pp (95\% interval $[-1.95,3.75]$). A regular continuation of the same parent won 831 on this panel. It used about 78 additional GPU-hours and 1.713 billion new samples, compared with about 49 GPU-hours and 555 million samples for the specialist. Practice distribution, use of search-derived training targets, and compute all differed between the continuations. The fixed-deck and full-game rows are different outcomes, so their two gains do not define a transferable fraction of combat skill.

\paragraph{Watching a payoff card under ordinary offers.}
Accuracy increases the damage of Shivs. A separate December 8 study followed a younger 36M Silent branch from training hour 28 to hour 30. On 2,000 common development and tracking-blind starts, its full-game wins rose from 605 to 706 (300 rescues, 199 regressions). The agent picked Accuracy 8 times in 1,150 eligible reward screens at hour 28 and 8 times in 1,152 at hour 30. Each count merges repeated displays of the same offer (Appendix~\ref{app:controls}). The branch improved while its uptake of this particular card stayed near 0.7\%. Its checkpoints also span changes to the engine. This observation concerns a different generation from the supplied-deck experiment and leaves other ways of assembling a Shiv deck open.

\subsection{Steering a frozen policy toward Shiv decks}
Can a released policy play another build if it sees ordinary offers but has a different preference among them? We froze the v2.2 Silent checkpoint and added a fixed bonus to the policy scores of 15 designated Shiv-family cards at rewards and shops. The policy still chose greedily among legal actions and played all combats with its original weights. We compared bonuses of 0, 2, 4, 6, and 8 on the same 2,000 starts in the Rust evaluation host (Figure~\ref{fig:steering}; protocol and error-excluded sensitivity checks in Appendix~\ref{app:controls}). A qualifying end deck contained at least one Accuracy or Phantom Blades and at least three copies of cards from the ten designated Shiv generators. Mixed Shiv--poison decks could qualify.

\begin{figure}[!htbp]
\centering
\includegraphics[width=.97\linewidth]{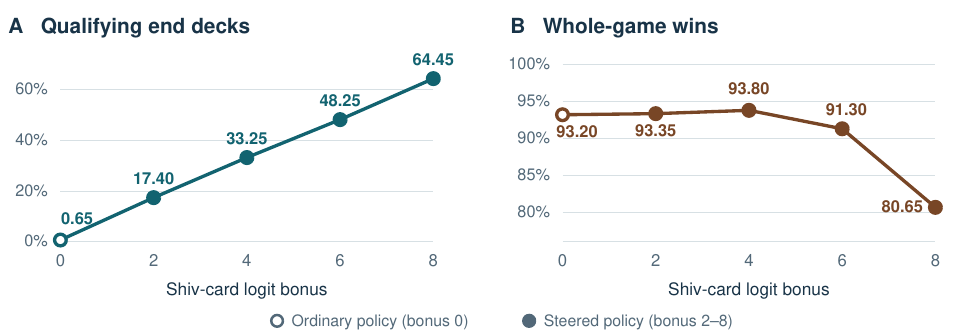}
\caption{External steering of a fixed Silent policy. Each point uses all 2,000 starts. Panel A counts the last recorded deck at termination. Panel B counts complete-game wins. Zero bonus (open circle) is the ordinary policy on this panel.}\label{fig:steering}
\end{figure}

At zero bonus, 13 decks qualified (0.65\%) and the policy won 1,864 games (93.20\%). At $+4$, 665 decks qualified (33.25\%) and the policy won 1,876 games. It rescued 47 previous nonwins and lost 35 previous wins, a change of $+0.60$ pp (pointwise 95\% interval $[-0.29,1.49]$). At $+8$, 1,289 decks qualified (64.45\%) and wins fell to 1,613 (80.65\%). The primary counts treat the 3--7 simulator errors per steered arm as nonwins; restricting to error-free pairs yields consistent margins (Appendix~\ref{app:controls}). Thus the intervention changed which decks the player built, with little net change in wins at the middle setting and a substantial cost at the strongest setting. The preference was supplied at inference time. A learned preference would need to persist after removing the bonus.

\section{Robustness of full-game results}\label{sec:runtime}
\subsection{A fixed Defect policy with different event information}
An evaluation discrepancy motivated an experiment that changed the resources available to the event encoder. The same frozen post-v2.2 Defect checkpoint (update 112,603) ran twice on each of 6,000 new seeds in the Rust host. Both arms used the same simulator library, machine, policy, and PyTorch build. One loaded the event localization table. The other passed an empty JSON object to the same loader and used the fallback features. The new seeds were checked for disjointness against the experiment's 40,274 historical seeds and a further 3,500 diagnostic seeds. Each arm completed all eight shards without a simulator step error. The original-game v2.2 scores come from Table~\ref{tab:release}; Table~\ref{tab:loc} reports the paired outcomes for this fresh-seed test.

\begin{table}[htbp]
\centering
\caption{Paired full games on fresh seeds under two observation settings. A cell counts seeds, with the localization table loaded on the row axis and omitted on the column axis.}\label{tab:loc}
\small
\begin{tabular}{@{}lrrr@{}}\toprule
Setting & Fallback: win & Fallback: loss & Total\\\midrule
Table loaded: win & 5,638 & 89 & 5,727\\
Table loaded: loss & 74 & 199 & 273\\\midrule
Total & 5,712 & 288 & 6,000\\\bottomrule
\end{tabular}
\end{table}

At least one matched initial event screen had a different action in 1,876 runs (31.3\%). Run-level victories differed on 163 seeds (Table~\ref{tab:loc}). Win rate was 95.45\% with the resource and 95.20\% using fallback. The paired margin was $+0.25$ pp (95\% interval $[-0.17,0.67]$, two-sided exact McNemar $p=0.273$). A change to the observations can visibly change behavior and have a much smaller net effect on terminal wins. Recording the observation resources, their checksums, and the fallback behavior is therefore part of the reproducibility protocol.

\subsection{Imitation from later-game teacher actions}
Two later experiments trained a Silent and a Fool student by offline imitation that included search-derived actions. Both were evaluated greedily against their parents. Each used a 1,000-start development panel and a separate, repeatedly monitored 1,000-start designated blind panel. Silent's parent was a previously selected checkpoint at update 272,514. The Fool parent was the hour-six checkpoint at update 291,948. Table~\ref{tab:offline} retains both splits so the reader can see where a net difference arose.

\begin{table}[htbp]
\centering
\caption{Wins before and after offline imitation. Each panel column gives parent and student wins out of 1,000. The final two columns use the union of the two panels.}\label{tab:offline}
\small
\begin{tabular}{@{}lccrrr@{}}\toprule
Character & Development & Designated blind & Net per 2,000 & Rescues & Regressions\\\midrule
Silent & $958\to957$ & $959\to942$ & $-18$ & 52 & 70\\
Fool & $871\to860$ & $883\to844$ & $-50$ & 142 & 192\\\bottomrule
\end{tabular}
\end{table}

The individual rescues show that each student made changes that helped some runs. Both lost more prior wins than they rescued. The net estimates were $-0.90$ pp for Silent and $-2.50$ pp for Fool. These observations apply to the particular teachers, sampling recipes, selected parents, and optimization runs. They motivate a specific deployment test: evaluate the frozen student with natural offers and greedy play against the former deployable policy on identical starts.

\subsection{Host and observation migration on a later Fool candidate}
Separately from the offline-imitation trials, a later online Fool deployment candidate (checkpoint 294,464) won 880/1,000 development games and 869/1,000 designated blind games. In the earlier server environment, the released update 255,133 had won 842 of the same 1,000 development seeds. The later candidate rescued 108 and regressed on 70, a net gain of 38 games ($+3.80$ pp). Because the comparison changed the host and observation revision (C\# Calc6r4 to Rust RC12b/Calc6r6) alongside the policy, the gain reflects the combined system update rather than weights alone. The local 837 and server-side 842 for the released update are separate measurements.

\section{Related systems and interpretation}
\term{Published agents} AlphaDefect trained character-specific PPO policies and compared greedy play with test-time search on builds 0.111.0 and 0.113.1. Its current revision acknowledges the independent agent and results shared by Huang \cite{alpha2}. Appendix~\ref{app:lineage} gives the published source for the predecessor Silent policies. Here we report the subsequent six-role system, its public v2.2 weights, matched game-level results, and the decisions that led to the released models. Chen and Xie studied failure-driven restarts and search-free deployment \cite{restart}. Comparisons within our experiments use a common seed bank and an explicit game version. The published systems span different builds, seed sets, and action interfaces, which prevents attributing score differences across papers to a learning algorithm.

\term{What a win rate describes} An aggregate for public deployments and an estimate of the effect of a training algorithm have different sources of variation. Sampling new starts measures uncertainty for a frozen policy. Estimating how often an initialization or curriculum succeeds also requires training replicas \cite{agarwal}. Here several lines share ancestors, and operators changed curricula and checkpoint selection during development. The acute input interventions in Appendix~\ref{app:features} freeze the weights, whereas the growth and imitation comparisons retain the training variation actually present. The recorded endpoints support choosing which specific policy to deploy on the measured protocol.

\term{Human play} The same-build community snapshot in Appendix~\ref{app:access} provides a descriptive reference for voluntary uploads. Its denominator weights games by upload frequency. It does not identify the skill distribution of individual players or head-to-head wins on identical starting conditions. A matched human comparison would require the effective seed, role, unlock state, build, and consistent treatment of abandonment. We make no expert-percentile claim.

\section{Conclusion}
The public release wins 5,510 of the 6,000 standard character--seed pairs. Its remaining losses are concentrated in boss encounters and are distributed unevenly across characters. Continuing the smaller Defect policy yielded more wins at the measured 48-GPU-hour deadline. In the separate comparison of two expanded policies, direct initialization retained more wins through 128 updates. Supplied-deck practice improved combat execution substantially while its observed advantage on natural starts was smaller, and external logit steering shifted terminal deck composition markedly with little net win-rate change at the middle setting. Paired full games show the gains and the losses hidden in a single average. A six-role evaluation on seeds generated after freezing all weights would extend the monitored-panel results. Multiple independent training replicas would address the separate question of recipe reliability.

\section*{Use of generative AI}
The author conceived and directed this work, including the system goals, training curricula, checkpoint interventions, and evaluation protocols. Working under the author's direction, Claude Code, Codex, and Antigravity assisted with software implementation, verification and analysis scripts, figure preparation, and manuscript drafting. Game evaluators recorded the actions and outcomes; the companion checks compare the release weights with published SHA-256 digests, reconstruct results from episode records or archived counts, and regenerate the figures from their numerical sources. The author reviewed and verified all code, figures, and claims, and takes full responsibility for the entire manuscript.

\vspace{6pt}
\begingroup\small\setlength{\parskip}{0pt}

\endgroup

\clearpage
\appendix
\section{Observation, action selection and a recorded decision}\label{app:decision}
\subsection*{What the observation and action records contain}
The encoder distinguishes four kinds of rows. Entity tokens enter transformer attention. Child rows, including enemy intents, attach to an owning entity. Variable rows attach numeric values to the entity or action they describe. A candidate action has its own row with references to the relevant token positions. A shared action scorer can therefore distinguish playing the same card against two enemies by the target reference. When a source or target is absent, the corresponding reference contributes no entity state. Observed position fields can encode order where the game supplies it, such as hand position or orb slot.

The input encoder selects columns explicitly. The global token includes current progression and public history, including the number of bosses defeated so far. Terminal results are recorded separately for evaluation. At inference, the unrestricted (``free'') card-removal setting allows alternate removal choices. The interface can still mask actions such as cancellation of certain upgrade prompts and selected potion discards. The observed result measures the combination of the evaluator's interface and the learned policy.

\subsection*{Following the trace through four records}
Figure~\ref{fig:decision-example} uses seed index zero and its first card reward. The pre-reward inventory had fourteen cards. Decision step 16 logged the three offers in order, one explicit skip option, and the selected offer index, 2 (zero-based). At the next inventory record, the deck contained one more copy of Escape Plan and the count of every other card was unchanged. At step 24, the combat log recorded Escape Plan being played from hand. The per-game summary of the same trajectory lists the same offers and selected card. The decision log preserves the action but omits the alternative score margins.

\subsection*{Number of decisions per game}
The final release ledgers contain 5,274,585 logged decisions across the 6,000 character--seed pairs (Table~\ref{tab:decision-horizons}). The unit is a host decision reported by the evaluator. Additional automatic engine steps have a separate counter. Counts include every complete game in the release table, so shorter losing runs contribute their observed lengths. The median across the 6,000 runs was 880 decisions. Each run contributes one terminal outcome to the release win rate.

\begin{table}[htbp]
\centering
\caption{Decision counts for the six released policies on their standard local panels.}\label{tab:decision-horizons}
\small
\begin{tabular}{@{}lrrr@{}}\toprule
Character & Decisions across 1,000 runs & Median per run & Min--max\\\midrule
Ironclad & 753,342 & 767.0 & 57--1,192\\
Silent & 1,005,476 & 1,001.5 & 65--1,660\\
Defect & 907,598 & 911.0 & 76--1,306\\
Regent & 918,785 & 923.0 & 92--1,373\\
Necrobinder & 934,523 & 942.5 & 67--1,465\\
Fool & 754,861 & 775.0 & 63--1,236\\\bottomrule
\end{tabular}
\end{table}
The accompanying CSV retains the role, ordered panel index, and decision count per game. It can be joined to the release outcomes by character and index.

\section{Checkpoint lineage and historical protocols}\label{app:lineage}
\subsection*{Locating a public policy}
The software tag, game build, character, and checkpoint update together identify a released policy. Table~\ref{tab:release-history} shows which snapshots were available for each family and when six-character coverage became available. Each entry specifies a public file selected along the training line. The selection dates differ from the dates of the corresponding training updates. The two earlier releases on game build 0.114.0 also used different evaluation panels in their public summaries. A learning curve requires repeated measurements under a common protocol.

\begin{table}[htbp]
\centering
\caption{Public checkpoint updates for four software releases. The heading gives the game build. A dash denotes a character for which that tag did not distribute weights.}\label{tab:release-history}
\small
\begin{tabular}{@{}lrrrr@{}}\toprule
 & v1.1 & v2.0 & v2.1 & v2.2\\
Character & 0.113.1 & 0.114.0 & 0.114.0 & 0.114.0\\\midrule
Ironclad    & 216,143 & 295,149 & 41,954 & 97,070\\
Silent      & 58,071 & 126,177 & 133,333 & 244,774\\
Defect      & 250,992 & 9,025 & 31,332 & 104,813\\
Regent      & --- & --- & 8,515 & 64,618\\
Necrobinder & --- & --- & 43,692 & 107,696\\
Fool        & 40,096 & 132,911 & 186,154 & 255,133\\
\bottomrule\end{tabular}
\end{table}

\subsection*{What was inherited}
Silent initialized the early S4/S25 small-policy family from the checkpoint at update 10,946. S34 started a larger student with a newly initialized optimizer. Its S25 teacher at update 213,783 had a cumulative counter of about 14.5 billion decisions, including experience from before specialization. S35 began from the S34 EMA. Later changes introduced a distributional value head and additional observation features on the 0.114.0 game build. A preserved S59 launch configuration names S35v3 update 175,728 as its source for a further input migration. The first AlphaDefect preprint reported the architecture and early evaluation of the independently developed Silent policies on build 0.113.1 (v1, Appendix E and Table 14) \cite{alpha1}.

Fool, Defect, Ironclad, Necrobinder, and Regent specialized from the later shared checkpoint at update 159,674. Their small-network teachers are identified individually in Figure~\ref{fig:lineage}. On Fool, the sequence included S37 distillation, S38 PPO continuation, and migration of the larger policy after a character rework. An S44f training configuration mixed ordinary episodes with episodes restricting melody cards. On Regent, an S47 setup randomly excluded a subset of draftable cards on a fraction of training episodes. These training interventions changed the distribution of available practice. The released evaluation used ordinary acquisition. Initializing a student, switching optimizers, adding encoder parameters, and migrating game builds are separate events. The records support these transitions at the named checkpoints. A branch-level counter includes shared ancestors if it was carried forward.

\subsection*{Reading the origin comparison}
The 4M Fool comparison used a random-initialization arm and a later-generalist arm in the same ordinary A10 game setting. At the common three-hour mark, the latter won 248/1,000 development starts and 255/1,000 designated blind starts. The corresponding starting counts were 172 and 165. The random arm won zero on each panel at that mark. Matching the random arm's raw sample count yielded 248 and 266 wins for the generalist arm. Evaluation seeds pair outcomes within this particular comparison. Equal wall time, raw sample count, and cumulative lifetime experience describe different resource budgets. The generalist already contained the experience of its parent before the experiment started. The accompanying records include the split panel counts, source digests, and paired outcome cells.

\subsection*{The earlier six-role monitoring snapshot}
A separate historical snapshot selected the most recent update on each designated ordinary line with a complete development and blind evaluation for that same update by December 1 at 09:39:52 UTC (Table~\ref{tab:history}). An update with only a new development result was ineligible. The two named banks are disjoint within each character. Across training, operators could observe results on both banks, so the second bank is a designated tracking blind set. These six weights differ from those in Table~\ref{tab:release}.

\begin{table}[htbp]
\centering
\caption{December 1 checkpoints. Each number is the win count from 1,000 starts. The six roles use the ordinary solo A10 protocol on build 0.114.0.}\label{tab:history}
\small
\begin{tabular}{@{}lrrrl@{}}\toprule
Character & Update & Development & Blind & Retained evidence\\\midrule
Ironclad & 63,815 & 912 & 910 & Per-game results\\
Silent & 204,576 & 920 & 932 & Per-game results\\
Defect & 73,742 & 946 & 956 & Per-game results\\
Regent & 32,421 & 912 & 936 & Completion log\\
Necrobinder & 70,412 & 897 & 879 & Per-game results\\
Fool & 215,917 & 798 & 803 & Per-game results\\\bottomrule
\end{tabular}
\end{table}
The companion retains ten role--panel ledgers from five checkpoints. The early Regent record has the aggregate and designated panel names. Its original per-seed ledger and identical checkpoint export were unavailable. The v2.2 Regent update 64,618 has a verified downloadable weight and complete local per-seed results. Pooling across the two generations would confound the policy and evaluation panel.

\section{Reconstructing the training contrasts}\label{app:controls}
\subsection*{Paired full-game outcomes}
For a given game seed, let $X$ and $Y$ equal one if the reference or candidate policy completes the run. Each seed contributes $D=Y-X$. If $g$ seeds change from loss to win and $\ell$ from win to loss, the difference in win rate is $\bar D=(g-\ell)/n$. We use pointwise approximate 95\% intervals $\bar D\pm1.96\,s_D/\sqrt n$, where $s_D$ is the sample standard deviation across the $n$ seed differences, and convert both endpoints to percentage points (Table~\ref{tab:pairedcontrols}). A full game is one observation regardless of its number of floors or combats. Every comparison below conditions on the trained policies.

\begin{table}[htbp]
\centering
\caption{Paired changes in complete-game win rate for fixed policies. Intervals use within-seed differences.}\label{tab:pairedcontrols}
\small
\begin{tabular}{@{}lrrrr@{}}\toprule
Candidate relative to reference & Starts & $g$ & $\ell$ & Change in pp [95\% interval]\\\midrule
Larger vs.\ smaller, 48 allocated GPU-h & 1,000 & 101 & 150 & $-4.90$ [$-7.99,-1.81$]\\
Larger at later endpoint vs.\ smaller at 48 h & 1,000 & 97 & 136 & $-3.90$ [$-6.88,-0.92$]\\
Direct vs.\ distilled, before online updates & 2,048 & 182 & 186 & $-0.20$ [$-2.03,1.64$]\\
Direct vs.\ distilled, after 128 updates & 2,048 & 229 & 164 & $+3.17$ [$1.28,5.07$]\\
Silent specialist vs.\ parent, natural starts & 1,000 & 110 & 101 & $+0.90$ [$-1.95,3.75$]\\
Silent specialist vs.\ regular continuation & 1,000 & 86 & 105 & $-1.90$ [$-4.61,0.81$]\\\bottomrule
\end{tabular}
\end{table}

The equal-allocation Defect study counted one turn-capped game in the larger arm as a nonwin. Its input list contains one row per seed with four outcomes in fixed order: teacher, small continuation, large model at 48 allocated GPU-hours, and large model at the later active-time endpoint. The small continuation used 48.00 active GPU-hours. All four columns can be paired directly by seed.

\subsection*{What the equal-update experiment holds fixed}
The direct and distilled branches took 1,588,368 and 1,588,548 new samples with the same training seed and 128 optimizer updates. Each was evaluated from its EMA weights. The two initial policies had almost equal win counts, but their outcomes differed on 368 of the 2,048 individual starts. Pairing each arm with its own starting point gave $+14$ net wins for direct growth and $-55$ for the distilled branch. A retrospective contrast formed the difference of these changes within each seed, $(Y_{\mathrm{direct},128}-Y_{\mathrm{direct},0})-(Y_{\mathrm{distilled},128}-Y_{\mathrm{distilled},0})$. The average was $+3.37$ pp $[0.77,5.96]$. This uses four outcomes per seed and was calculated after inspecting the endpoints.

A later comparison placed the direct initialization in the student's 18.45M layout. It won 1,762 games against the distilled branch's 1,717 on the same 2,048-seed bank, with 229 rescues and 184 regressions ($+2.20$ pp $[0.25,4.14]$). That architectural check reused the benchmark. Across these trials, an evaluation with more game seeds can refine a difference for the recorded weights. Estimating an expected effect of initialization across training runs requires multiple optimization trajectories.

\subsection*{Fixed entries, natural games, and repeated offers}
The supplied-deck experiment preserves the number of combat entries, redraws, and overall paired cells. The original assignment of the wins and losses to each entry is unavailable. Redraws from the same entry share the encounter and starting resources, so the published combat contrasts give the observed counts. The natural specialist--parent comparison has 702 common wins, 110 specialist-only wins, 101 parent-only wins, and 87 common nonwins. The regular continuation, update 44,510, was selected before its next development score was available. All three checkpoints played the same natural starts.

For the younger Silent branch, define a reward screen within a run by act, floor, and the ordered list of card identities as offered. Merge repeated displays under that key and retain the last nonempty selection. Count a screen once if Accuracy is present, ignoring upgrade suffixes when identifying the card. This yields an offer-weighted selection rate. Several screens can come from the same seed. The 1,150 and 1,152 eligible screens pool 1,000 development plus 1,000 designated blind starts for each frozen checkpoint. Full-game comparisons on this panel retain all 2,000 starts.

The numerical companion provides the inputs to both Defect comparisons, the archived paired counts for the historical Silent assays, and the latest Silent outcome and reward counts by seed. Running \texttt{controls-reproduce.py} computes these contrasts. Its optional figure mode recreates Figures~\ref{fig:control-growth} and~\ref{fig:control-transfer} from the same files.

\subsection*{Acquisition steering on natural offers}
Figure~\ref{fig:steering} used the released Silent update 244,774, evaluated with the Rust RC11b/Calc6r4 host on build 0.114.0. All five conditions used the identical consecutive seed identifiers 76,010,001 through 76,012,000. At an eligible reward or shop screen, a legal, affordable Shiv-family card received the specified additive bonus to its action logit before greedy selection. Map, combat, and other decisions used the frozen policy. The numerical companion lists all 15 bonus-eligible cards and the payoff and generator sets defining the deck outcome. A qualifying deck could use repeated copies of a generator. Counting last recorded decks for all starts retains those of losing and interrupted runs.

With bonuses of $+2,+4,+6,+8$, the numbers of seeds rescued relative to zero were 22, 47, 70, and 66. The corresponding numbers of prior wins lost were 19, 35, 108, and 317. Each error counted as a nonwin in the primary analysis. Restricting each comparison to pairs with a recorded win or loss in both arms gave win-rate changes of $+0.05,+0.45,-1.86,-12.58$ pp on 1,992, 1,991, 1,989, and 1,988 pairs, respectively. These comparisons share their zero-bonus outcomes and report pointwise uncertainty. Selecting a bonus after seeing the curve would require testing that choice on a separate set of starts. The companion supplies the archived counts and paired outcome cells used here.

\section{Panel construction, paired estimates and retries}\label{app:panels}
\subsection*{Units and denominator}
A start is keyed by the ordered pair (character, seed string). To compare two deployments we match those keys and keep one authoritative, completed panel entry per key. For one character and one fixed policy the reported rate is the number of wins divided by 1,000. The six-role estimate gives each character weight $1/6$. This is a declared deployment mix. A different mix of characters would generally produce a different aggregate.

The previous local baseline and v2.2 each contain the same 6,000 keys. A win requires a victory terminal and four defeated bosses. The sole baseline abort is retained as a nonwin. The public-weight panel has only win and loss terminals. The resulting four cells are 5,160 joint wins, 350 release-only wins, 311 baseline-only wins, and 179 joint nonwins. For paired binary outcomes, writing $g$ for rescues and $\ell$ for regressions gives
\[
 \widehat{\Delta}=\frac{g-\ell}{n}, \qquad
 \widehat{\mathrm{SE}}_{\mathrm{paired}}=
 \sqrt{\frac{g+\ell-(g-\ell)^2/n}{n(n-1)}}.
\]
The second expression applies when paired differences are independent across the units sampled. Coupling the initial seed is a common-random-numbers design \cite{crn}. Different policies may then take different paths and see different opportunities.

\subsection*{Dependence between character panels}
The six role panels contain 2,400 unique seed strings. Of these, 300 appear in all six roles, 700 appear only in the four-role group (Ironclad, Silent, Defect, and Fool), and 700 each appear exclusively in Regent or Necrobinder. For the two aggregate intervals, draw seeds with replacement within each of these four membership strata. Each sampled seed carries all its character outcomes, for both deployments. This gives exactly 1,000 observations per character in every resample. We used 100,000 replicates, PCG64 seed 20261208, and percentile endpoints with linear quantile interpolation. The bootstrap targets within-stratum seed variability for fixed trained policies. Repeated panel use, selection of weights, and variability of training initializations are outside that calculation.

The cluster intervals for the release (5,464 to 5,555 wins per 6,000 equivalent observations) and its paired change ($-13$ to $+90$) can be reproduced with \texttt{cluster\_interval.py}. Figure~\ref{fig:release} uses separate Wilson score intervals for each role. Those intervals describe a single fixed policy over seeds and do not compare two policies. For the separate 6,000-seed event-resource comparison the seeds are distinct, and both conditions ran on every seed. Its interval uses the equation above, and the two-sided exact McNemar test conditions on the 163 discordant pairs.

\subsection*{Repeat attempts}
The six final per-role ledgers are complete. The separate append-only Necrobinder trace includes 1,158 attempts for 1,000 seeds. Retrying can change a terminal outcome. Four seeds have different win indicators across attempts. Finalizing one record per seed gives 921 wins, and retaining the first attempt per seed also gives 921, with different winning seeds in the two sets. The other five release roles have 1,000 entries in their append-only traces. The numerical companion uses the authoritative panel outputs for the point estimates. A replay that differs on an individual run can still yield the same total.

\section{Observation-package and collector checks}\label{app:features}
\subsection*{Switching feature packages at a fixed checkpoint}
We recovered eleven historical paired tests of two feature-package revisions. Within each test, evaluation started from the same checkpoint on the same 1,000 development seeds before and after switching the inputs. The test included the reset configuration and the corresponding input layout. There were no optimizer updates between the two evaluations. Table~\ref{tab:input} gives every recovered ordinary A10 row. The numerical archive also retains two Silent Dread-mode pairs with their own mode labels.

\begin{table}[htbp]
\centering
\caption{Win counts with the earlier and revised input packages. Each pair of columns compares two configurations within a revision. The two revisions are separate experiments.}\label{tab:input}
\small
\begin{tabular}{@{}lrrrrrr@{}}\toprule
 & \multicolumn{3}{c}{First revision} & \multicolumn{3}{c}{Second revision}\\
\cmidrule(lr){2-4}\cmidrule(lr){5-7}
Character & Earlier & Revised & Net & Earlier & Revised & Net\\\midrule
Ironclad & 855 & 853 & $-2$ & 852 & 855 & $+3$\\
Silent & --- & --- & --- & 907 & 904 & $-3$\\
Defect & 900 & 899 & $-1$ & 894 & 887 & $-7$\\
Necrobinder & 796 & 807 & $+11$ & 805 & 810 & $+5$\\
Fool & 704 & 702 & $-2$ & 702 & 711 & $+9$\\\bottomrule
\end{tabular}
\end{table}

For example, the second Fool comparison changed 49 outcomes: 29 previous losses became wins and 20 previous wins became losses. The revised package gained nine wins overall. For Defect, the same revision rescued 20 and regressed on 27. These signs and counts concern the immediate effect of exposing a previously trained policy to a different representation. The effect of learning with the input for many updates is a separate question. Regent has no archived pair in these tests.

\subsection*{Terminal-label throughput}
For each measured training window, let $N_W,N_L$ denote collected action counts from winning and losing runs and $M_W,M_L$ the corresponding masked terminal-label counts. The masked fraction is $(M_W+M_L)/(N_W+N_L)$. If the window lasts $t$ seconds on $G$ allocated GPUs, retained actions per GPU-hour are $(N_W+N_L-M_W-M_L)3600/(tG)$ (Table~\ref{tab:cache}). These counts have actions as their unit. Several actions can come from the same game.

\begin{table}[htbp]
\centering
\caption{Two four-GPU Silent schedules. Each cell gives the masked fraction (\%) and the rate of retained actions (millions per allocated GPU-hour). The starting state was restored for tests within a schedule. The caps were tested in fixed order.}\label{tab:cache}
\small
\begin{tabular}{@{}lrrr@{}}\toprule
 & \multicolumn{3}{c}{Masked (\%) / Retained (M per GPU-h)}\\
\cmidrule(lr){2-4}
Schedule & Cap 1,024 & Cap 1,280 & Cap 1,536\\\midrule
Standard continuation & 43.13 / 15.72 & 8.06 / 26.33 & 0.80 / 28.86\\
Specialist schedule & 42.90 / 10.10 & 8.59 / 15.97 & 0.96 / 17.45\\\bottomrule
\end{tabular}
\end{table}
A two-GPU Defect post-warmup comparison gained 4.75\% in retained labels per allocated GPU-hour when the cap increased from 1,024 to 1,280. The smaller change is consistent with that schedule already masking a smaller share. Comparisons between schedules also depend on hardware, trajectory lengths, and actor throughput. These measurements motivate a separate equal-budget training test before attributing an increase in wins to the collector change.

\section{Reproducing the results and obtaining the weights}\label{app:access}
\subsection*{Weight identity and replay}
Obtain the six EMA files from the v2.2 release assets \cite{release}. The tag's legacy \texttt{models/manifest.json} describes v2.1. For this study, compare the downloaded file digest with \texttt{release-v22.json} in the numerical archive and use the specified release update (Table~\ref{tab:assets}). The archive stores the full SHA-256 values and the original download URLs. It also records the model width, layer count, optimizer parameters, and architecture flags extracted from the evaluated files.

\begin{table}[htbp]
\centering
\caption{v2.2 weight identifiers and monitoring results. SHA-256 prefixes are shown for visual reference. Server columns are wins per 1,000 on the archived server panels for the same weight. A dash indicates a missing server blind result in the release record.}\label{tab:assets}
\small
\begin{tabular}{@{}lrlrrr@{}}\toprule
Character & Update & Digest prefix & Local dev. & Server dev. & Server blind\\\midrule
Ironclad & 97,070 & \texttt{c79ee4cafc1f} & 919 & 918 & 942\\
Silent & 244,774 & \texttt{a9637cc156e5} & 943 & 946 & 940\\
Defect & 104,813 & \texttt{7ccd0b179b18} & 956 & 954 & 962\\
Regent & 64,618 & \texttt{d8a02d6ed837} & 934 & 946 & ---\\
Necrobinder & 107,696 & \texttt{db5b4ef330d0} & 921 & 933 & 900\\
Fool & 255,133 & \texttt{579f2cad5bc2} & 837 & 842 & ---\\\bottomrule
\end{tabular}
\end{table}

An engine replay requires a licensed v0.114.0 game installation for the original-engine experiments, matching host, vocabulary, input configuration, action masks, and the role-specific seed list. The local reference used greedy selection, EMA parameters, unrestricted (``free'') rewards, the baseline habit wrapper, a removal-rating configuration, and reset flags 134216475. The public code and seeds are linked in the tagged repository \cite{code}. Verifying numerical results alone requires neither an installation nor an accelerator. For the separate event-resource experiment, the paired CSV and protocol record the frozen training-checkpoint digest, native library digest, resource digest, fallback condition, and seed generator. This distinction matters if a replay is attempted outside the original release host.

\subsection*{Community cohort and the scope of comparison}
The archived Spire Codex solo summary on build 0.114.0 was retrieved on December 2 with a data watermark of December 1 \cite{community}. Its A10 query bracket returned 11,688 uploads, including 1,294 labeled at ascension five. Filtering the character-by-ascension cells to the recorded value ten gives 1,225 wins in 10,394 uploads (11.8\%). The denominator contains 2,319 abandoned runs. Omitting them gives 1,225/8,075 (15.2\%). The cohort records 320/2,367 wins for Ironclad, 278/2,204 for Silent, 134/1,254 for Defect, 134/1,131 for Regent, 220/1,220 for Necrobinder, and 139/2,218 for Fool. These are game-weighted results for people who chose to upload. Individual skill percentiles and same-start human--agent differences require other data.

\subsection*{Numerical companion}
Extract the ancillary ZIP to an empty directory. Run \texttt{python verify\_all.py} to verify the numerical files and reproduce the release results, seed-cluster intervals, terminal-room counts, frozen-checkpoint interventions, and training contrasts. To check downloaded weight bytes as well, pass \texttt{-{}-weights} and their directory to the same program. The verifier uses Python and NumPy. The README lists the additional dependencies for regenerating the vector figures. Each evidence file is checksummed. For each study, the README specifies the observational unit, the comparison policy, the data file, and the corresponding paper section. Identifiable machine paths and private project correspondence are retained in a separate author-side provenance record.

\end{document}